%% file: MAIN-ARXIV.tex
\documentclass[conference]{IEEEtran}
\IEEEoverridecommandlockouts
\usepackage{cite}
\usepackage{amsmath,amssymb,amsfonts}
\usepackage{algorithmic}
\usepackage{graphicx}
\usepackage{textcomp,multirow,multicol}
\usepackage{soul,xcolor}
\usepackage{todonotes}

\def\BibTeX{{\rm B\kern-.05em{\sc i\kern-.025em b}\kern-.08em
    T\kern-.1667em\lower.7ex\hbox{E}\kern-.125emX}}

\usepackage{listings}
\usepackage{tikz}
\usetikzlibrary{arrows}
\usetikzlibrary{calc}
\usetikzlibrary{positioning}
\usetikzlibrary{fit}
\usetikzlibrary{quotes}

\newcommand{\DEBUG}[1]{}     
\usepackage[T1]{fontenc}

\usepackage{url}
\usepackage{subcaption}

\begin{document}

\title{Real-time Procedural Generation \\ of Coherent Infinite Multi-biome 2D Landscapes
\thanks{An abridged version of this paper has been accepted for publication at the 2026 IEEE Conference on Games (CoG).
\\
\indent This article is based on the work of COST Action CA22145 -- GameTable, supported by COST (European Cooperation in Science and Technology).
\\
\indent This research was supported in part by the National Science Centre, Poland, under project number 2021/41/B/ST6/03691 (Jakub Kowalski).
}
}

\makeatletter
\newcommand{\linebreakand}{%
  \end{@IEEEauthorhalign}
  \hfill\mbox{}\par
  \mbox{}\hfill\begin{@IEEEauthorhalign}
}
\makeatother

\author{

    \IEEEauthorblockN{José Martins}
    \IEEEauthorblockA{\textit{University of Porto} \\
    joseapmartins2003@gmail.com}
    \and
    \IEEEauthorblockN{Francisco Cardoso}
    \IEEEauthorblockA{\textit{University of Porto} \\
    franciscocardoso.3003@gmail.com}
    \and
    \IEEEauthorblockN{Cedric Hartz}
    \IEEEauthorblockA{\textit{University of Paderborn} \\
    cedric.hartz@gmx.de}

\linebreakand 
    \IEEEauthorblockN{Kinga Skorupska}
    \IEEEauthorblockA{\textit{NASK - National Research Institute}\\
    kinga.skorupska@nask.pl}
    \and
    \IEEEauthorblockN{Jakub Kowalski}
    \IEEEauthorblockA{\textit{University of Wroc{\l}aw} \\
    jakub.kowalski@cs.uni.wroc.pl}

}

\maketitle

\begin{abstract}
We present a procedural generation framework for an infinite, real-time 2D top-down world that achieves environmental coherence through physically inspired simulations. Unlike traditional forward simulations, our approach, based on a novel Reverse Characteristic Tracing algorithm, reproduces physically plausible phenomena such as orographic rain shadows, snow-capped peaks, and river-fed oases while maintaining strict locality. To ensure consistency without global context, we use a deterministic chunk-based pipeline supported by spatial hashing and probabilistic Whittaker-based biome blending, yielding smooth ecological transitions. A multi-resolution optimization of the moisture simulation provides an approximately 140$\times$ speedup, enabling real-time execution. We validate the framework in an interactive demo with layer-wise visualization of the generation process, showing complex, consistent ecological patterns across infinite boundaries.
\end{abstract}


\section{Introduction}

Many video games are centered around expansive worlds where players can fight, complete quests, explore, and build structures. As a result, game developers have to create large game maps, which are still attractive to explore. This task is not easy, especially for small studios and teams, and requires significant effort, time and financial resources.
Procedural Content Generation (PCG) is a common solution, allowing the creation of a potentially endless amount of data while still meeting the criteria for playability and interest from the player's point of view \cite{amato2017procedural,9898527}.

The primary challenge of PCG is to ensure that, despite the random generation, the resulting content appears natural and adheres to the laws of nature within the game world, while remaining computationally feasible and interesting to players. Thus, a number of approaches, algorithms, and evaluation methods, spanning many domains of artificial intelligence from rule-based systems, through evolutionary computation, to neural networks, have been developed over the years \cite{pcgbook,yannakakis2025artificial}.

Generation of realistic terrain and landscapes is a particular application of PCG, and it is especially useful, as nearly any virtual world, 2D or 3D, contains ground in one form or another.
Key demands on the terrain are that it is visually pleasing, believable and coherent, but also that it is large enough to explore.

Although there are various methods for generating terrain, the most widely spread are ones based on noise and fractals \cite{Perlin1985}.
The numerous approaches that fall under this category are applied not only in academic research and small indie games but are also an important part of some AAA game franchises.
Among notable examples, we can mention Minecraft \cite{Mojang2011Minecraft}, RimWorld \cite{Ludeon2018RimWorld}, Factorio \cite{Factorio}, and, of course, the Civilization series \cite{CivilizationVI}.

\subsection{Contribution}

In this paper, we propose a PCG pipeline for generating infinite two-dimensional terrain, featuring coherent and physics-based biome distribution.

Our approach allows a call-by-need style of loading (or reloading) chunks of the map, ensuring local consistency in generated terrain.
The proposed method is highly customizable via simple parametrization and reshaping input noise functions, allowing the creation and handling of multiple distinct biomes with different behaviors.

We ensure the believability of the generated terrain through several methods. First, we simulate local climate with wind on a continuous vector field, and moisture movement with our proposed Reverse Characteristic Tracing algorithm. We also generate a hydrology model that depends on altitude and temperature and allows continuous rivers. Finally, we classify areas into biomes based on the Whittaker diagram \cite{whittaker1975communities} relying on moisture and temperature, and blend them for smooth transitions with consistent asset placement.

We implemented our methodology as an interactive playable demo that visualizes each layer of computation.

\section{Related Work}

\subsection{Infinite Worlds}
Infinite worlds are well-suited for players who enjoy exploration, granting them a sense of autonomy, allowing for self-directed goal setting and sensemaking. This aligns with broader SDT-based games research, in which autonomy and competence satisfaction are commonly associated with enjoyment and continued engagement \cite{SDTandGames_2024}. However, PCG-only content often struggles to provide coherence with a meaningful difference, so the generated variety may be experienced as repetitive. For generated worlds to remain engaging, they need strong internal coherence, so players can identify patterns, form expectations, and build their own interpretations of the world. An example of this is a group of archaeogamers who conducted their Archaeological Survey of No Man's Sky \cite{archeogamersNMS} following a constructed Code of Conduct.

Several algorithmic research approaches have explored the generation of infinite content in specific domains. These include cave generation using cellular automata \cite{johnson2010cellular}, endless 2D platform levels via evolutionary algorithms \cite{9291659} and creating infinite, flexible VR spaces capable of rendering impossible layouts by leveraging virtual portals \cite{keunen2021infinite}.

\subsection{Terrain Generation}
For generating 2D and 3D terrain, a variety of generation techniques have been tried \cite{valencia2019methods}.
Physics-based approaches focus on creating realistic results by simulating natural processes such as fluids, erosion, and hydrodynamics \cite{10.1145/311535.311548,musgrave1989synthesis,benevs2002visual}.
These techniques are regularly improved in various ways, including propositions of new algorithms \cite{benevs2006hydraulic,lim2022visually},
optimizations aimed at fast GPU computations \cite{vst2008interactive,bezin2010interactive}, or taking into account specific applications such as video games \cite{stam2003real}.
Recently, various neural network related algorithms have also been used for the task, including mainly Generative Adversarial Networks \cite{wulff2017deep,voulgaris2021procedural} and Diffusion Models \cite{lochner2023interactive,goslin2025terrain}.

Still, classic noise-based algorithms are popular, as compared to other approaches, they are easy to understand, implement, and computationally efficient \cite{archer2011procedurally,11200410}.
Paired with rule-based biome-assignment systems, they are able to create simplistic, but often good-enough worlds \cite{zhou2025procedural}.
Noise-based procedural generation of terrain and even planet-like worlds is widely used in commercial computer games \cite{CivilizationVI,Factorio,DwarfFortress}.

AutoBiomes system \cite{autobiomes} presents a procedural 3D terrain generation method for Unreal Engine 4, and was the main inspiration for our work. The main idea is to generate terrain based on multiple environment maps in order to create a coherent, natural-looking world. It proposes a pipeline that eliminates the common usage of ``simplex noise $\rightarrow$ heightmap $\rightarrow$ texture'' and instead focuses on generating multiple environment maps that influence each other, in order to create a more complex and believable world.

\section{Overview of the Approach}

\subsection{Generation Pipeline}

The system we propose is based on a layered, dependency-driven generation pipeline. Rather than mapping noise directly to terrain features, the world is built through a series of environment maps, each capturing a specific physical or ecological property. These maps are generated and processed in a predefined sequence.

Figure \ref{fig:generation_pipeline} presents an overview of the generation pipeline of the proposed method, highlighting the dependencies between each stage, i.e., an arrow from \textit{temperature} to \textit{water\_level} signifies that the generation of the water level uses the temperature.
Implemented dependencies were chosen because of their straightforward applicability and relatively simple real-world interpretation. The resulting pipeline is complex enough for the purpose of presenting our methodology, but in practice, there is no real limit to the complexity, and it should be adjusted to match the actual requirements of the project.

\begin{figure}
    \centering
    \input{img/generation_pipeline}
    \caption{Generation pipeline with dependency arrows.}
    \label{fig:generation_pipeline}
\end{figure}
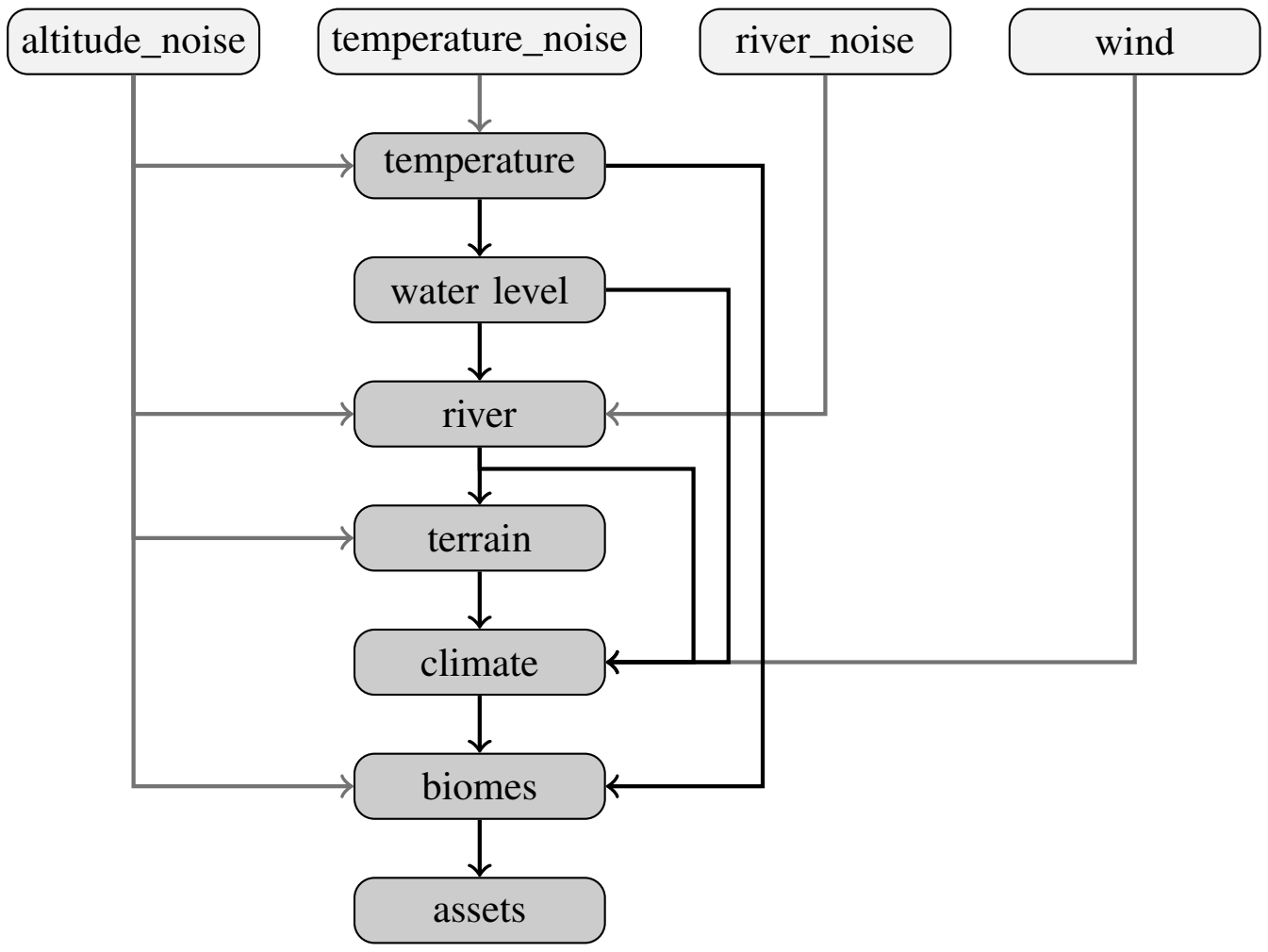

\subsection{Chunk-based Loading} \label{sec:chunks}

With the design goals in mind, including real-time infinite-world generation with local coherence, the implementation uses a chunk-based system. The world is divided into fixed-size chunks (in our case, square-shaped). This approach allows loading specific portions of the world as needed within a defined radius around the player. Each chunk uses the previously mentioned generation pipeline to create its environment upon loading.

However, there is a question of how to ensure consistency at chunk borders. One approach \cite{johnson2010cellular} is to implement chunk generation as a two-stage process. In the first stage, the chunk object is instantiated without creating its surrounding chunks. During the second stage, the chunk is generated in its final form. At this point, the surrounding chunk objects need to exist, but it suffices to have them created, rather than fully generated.

This two-phase approach can be abandoned when the generation process is based solely on combining the noise maps, which is our case. When a specific point in the neighbourhood is required, its value can be computed on demand, regardless of the distance to the current chunk.

One drawback of this approach is that some points may be calculated multiple times, increasing the computational cost. The other is that all features are, by necessity, correlated with the infinite-resolution initial data. When chunks are generated in a single pass, it may be challenging to place rivers, which are often generated as a separate process \cite{CivilizationVI}. Our solution to this problem is described in Section~\ref{sec:rivers}.

\begin{figure*}
    \begin{subfigure}[b]{0.42\linewidth}
        \centering
        \includegraphics[width=\linewidth]{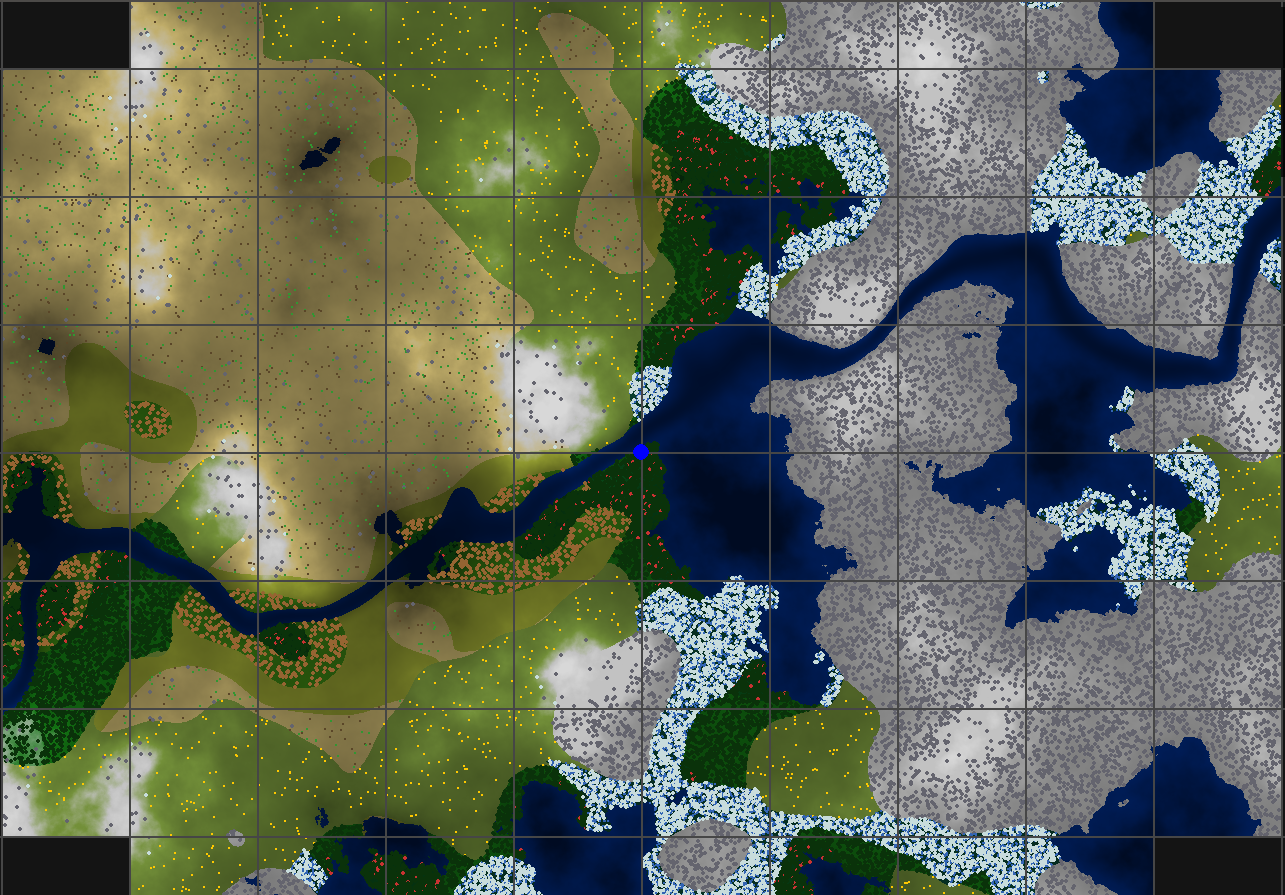}
        \caption{Biome Map}
    \end{subfigure}
    \centering
    \begin{subfigure}[b]{0.42\linewidth}
        \centering
        \includegraphics[width=\linewidth]{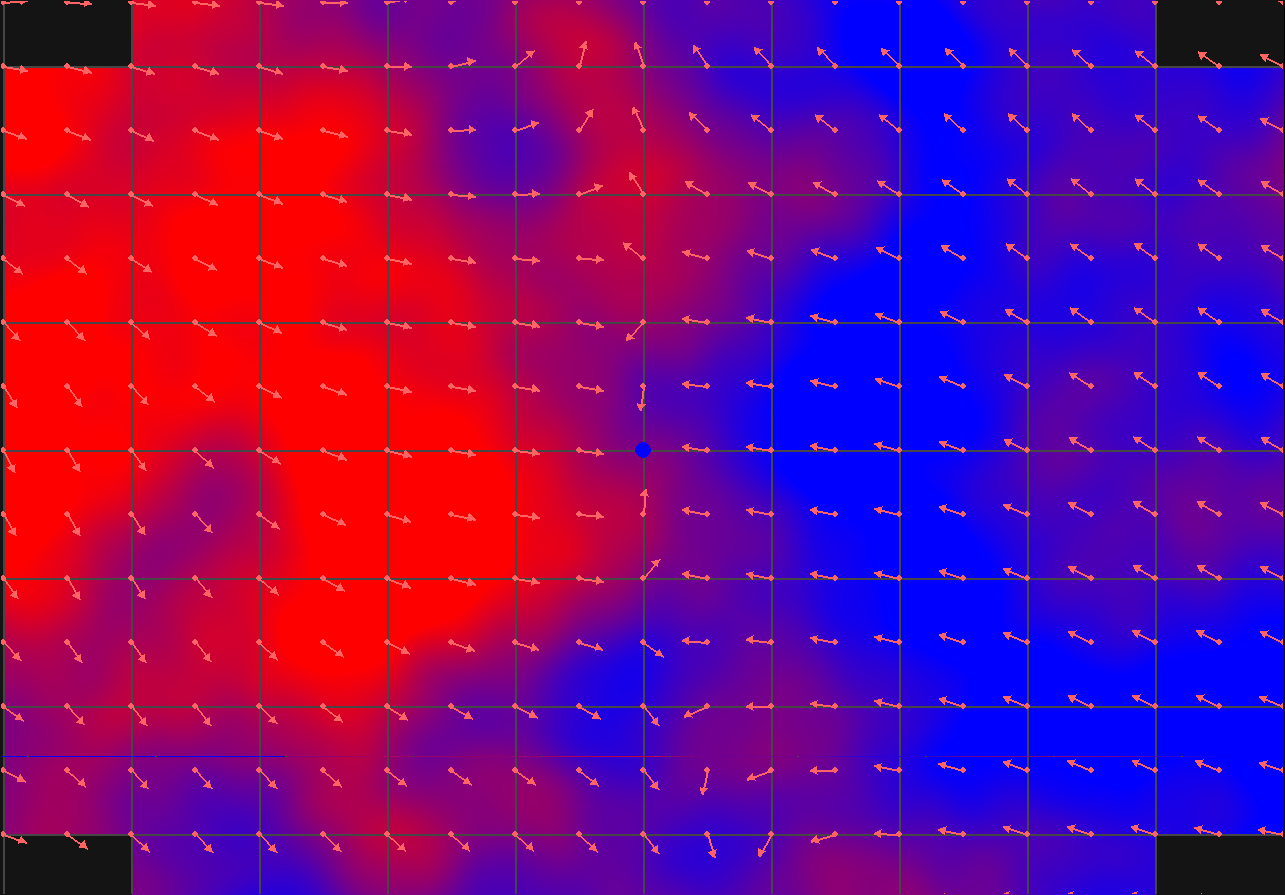}
        \caption{Temperature Map with wind vectors}
    \end{subfigure}
    \hfill
        \begin{subfigure}[b]{0.42\linewidth}
        \centering
        \includegraphics[width=\linewidth]{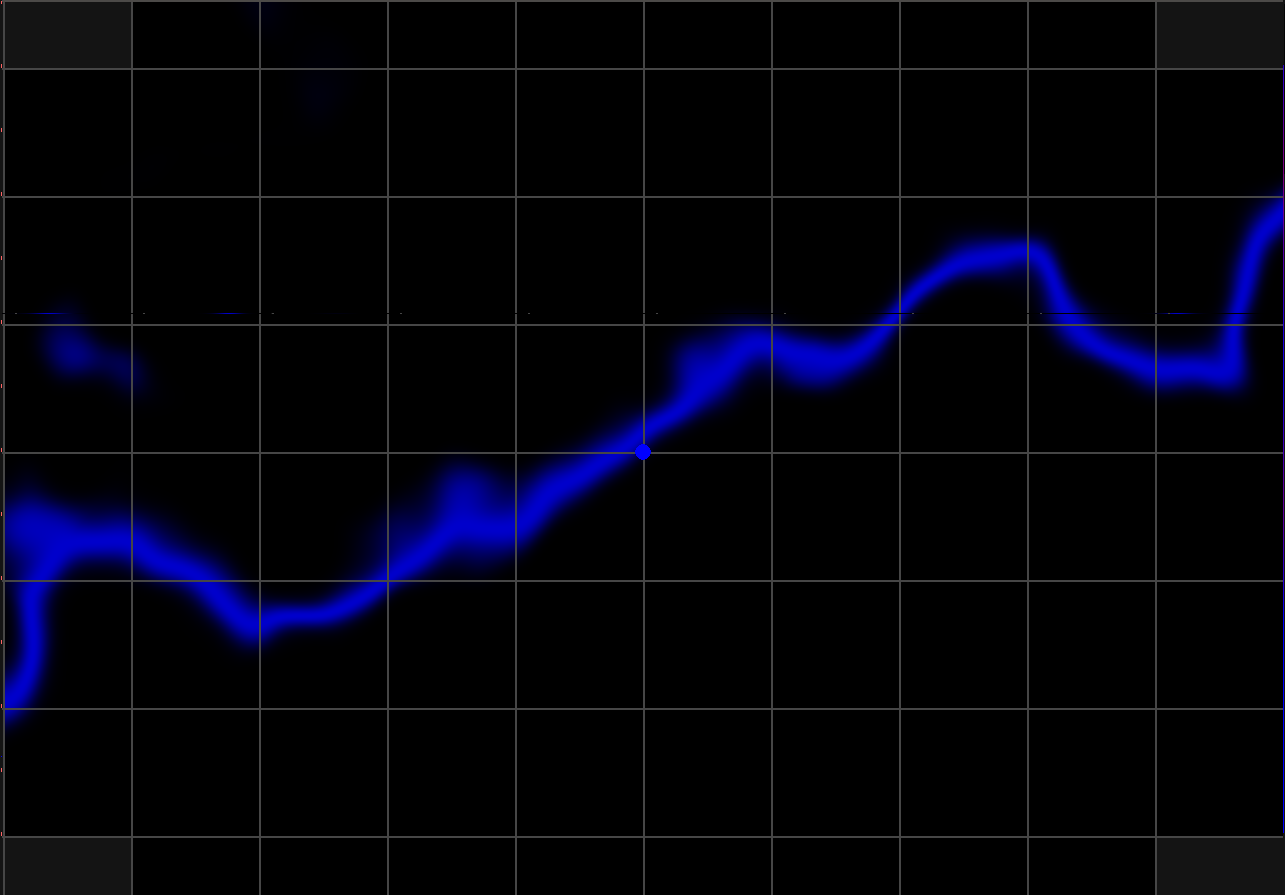}
        \caption{River Map}
    \end{subfigure}
    \centering
    \begin{subfigure}[b]{0.42\linewidth}
        \centering
        \includegraphics[width=\linewidth]{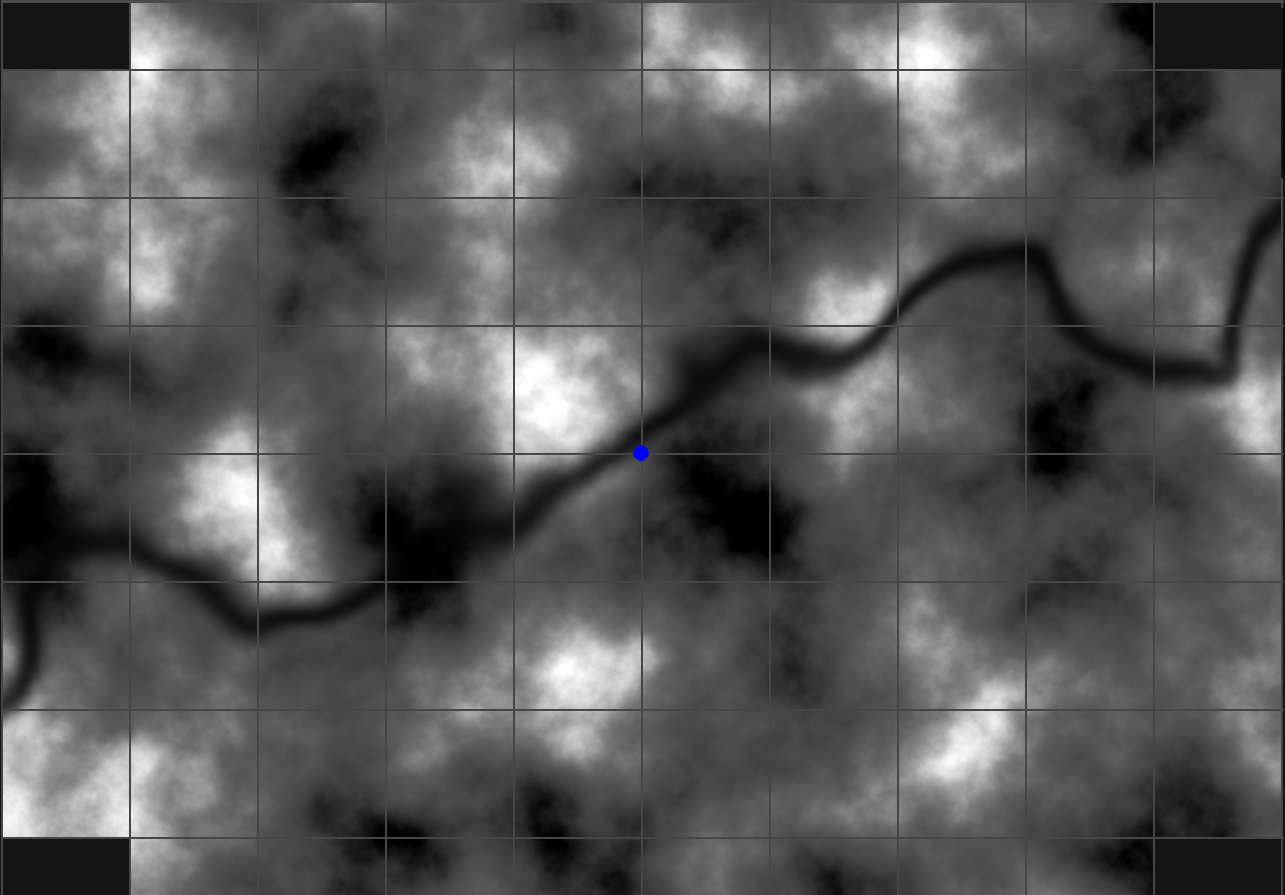}
        \caption{Altitude Map}
    \end{subfigure}
    \hfill
    \caption{Multiple layers of generated terrain with visible chunk grid.}
    \label{fig:renders}
\end{figure*}

\subsection{Noise Maps}

The pipeline begins with four synthetic noise maps for \textit{altitude}, \textit{temperature}, \textit{rivers}, and \textit{wind}. This establishes the broad structural patterns of the world. The raw noise maps are not applied directly to the world, but are instead processed by subsequent simulations, such as wind and precipitation.

The idea is to process multiple environment maps, one for each step in the pipeline. An environment map encodes a function $\mathbb{Z}^2 \rightarrow [0,1]$, where $\mathbb{Z}^2$ is the space of $(x, y)$ integer coordinates of the world.
For example, as the generation pipeline indicates, the water level map is not a noise map, but it is instead calculated solely based on the temperature map.
Note that all operations at all generation stages are deterministic. The seed-based randomness is introduced only at the beginning of the process, influencing the noise maps.

It is possible to customize the behavior of the simulation at this stage. The initial simplex noise can be adjusted using reshaping functions to better fulfill the purpose of each specific map. A reshaping function $[0,1] \rightarrow [0,1]$ is applied to an environment map per pixel and allows the noise to be remapped to any desired shape (see Figure~\ref{fig:altitude_reshaping} for an example).

\begin{figure}[h!]
    \centering
    \begin{subfigure}[b]{0.48\linewidth}
        \centering
        \includegraphics[width=\linewidth]{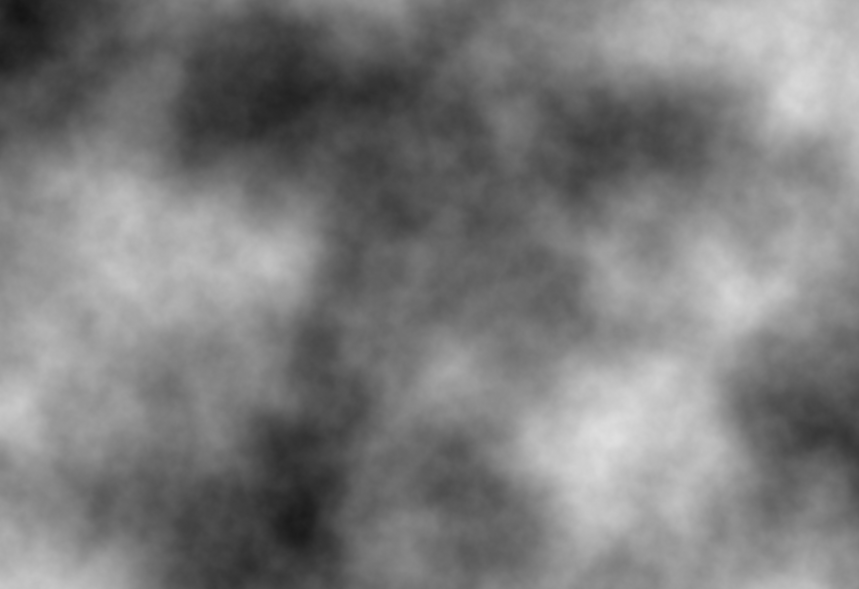}
        \caption{Raw noise}
    \end{subfigure}
    \hfill
    \begin{subfigure}[b]{0.48\linewidth}
        \centering
        \includegraphics[width=\linewidth]{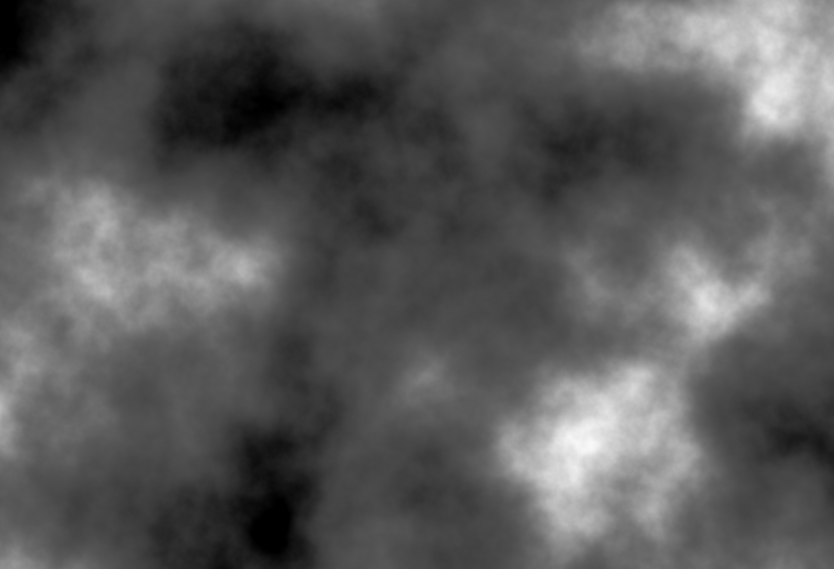}
        \caption{After reshaping}
    \end{subfigure}

    \caption{Visualizing the effect of altitude reshaping. (a) Raw altitude\_noise. (b) Reshaped noise.}
    \label{fig:altitude_reshaping}
\end{figure}

\subsection{Biomes and World Objects}

The final stages of the process are responsible for the placement of biomes and biome-dependent world objects. The assignment of biomes follows a rule set known as a Whittaker diagram and is mainly based on the temperature and precipitation maps from the previous simulation steps. The placement follows a probabilistic approach that enables gradual biome transitions and prevents sharp ecological boundaries. Ultimately, the calculated biome distributions direct the placement of world objects and vegetation, ensuring that assets align with the local biome and climate. There is no limitation on what such objects can be, and what rules they are required to meet. In our example, we used several objects, such as different types of trees and rocks.

\section{Implementation}

According to our proposed approach, we have implemented a demo that is available open source\footnote{Source code of our project: \url{https://github.com/ZeAntonioM/WGen-2D}} and allows visualizing our approach in detail (see Figure~\ref{fig:renders}).

The project was implemented in Python, using \texttt{pygame}\footnote{Pygame v2.6.0 (2024). \url{https://www.pygame.org/}.} to provide interactive visualization. The user can traverse a potentially infinite real-time-generated map and access multiple views, showcasing the environment maps used for world generation. Figure~\ref{fig:demo_gui} shows all available GUI options.

The generation mechanism uses the \texttt{pyfastnoiselite}\footnote{Pyfastnoiselite v0.0.7 (2025). \url{https://pypi.org/project/pyfastnoiselite/}.} wrapper for the \texttt{FastNoiseLite}\footnote{J. Peck, ``FastNoiseLite'' \url{https://github.com/Auburn/FastNoiseLite}.} library to generate noise maps.
Although Python generally exhibits slower performance compared to other programming languages, this limitation is not crucial in the proposed pipeline, as performance-critical code can be delegated to optimized libraries like \texttt{numpy}.

\begin{figure}
    \centering
    \includegraphics[width=0.95\linewidth]{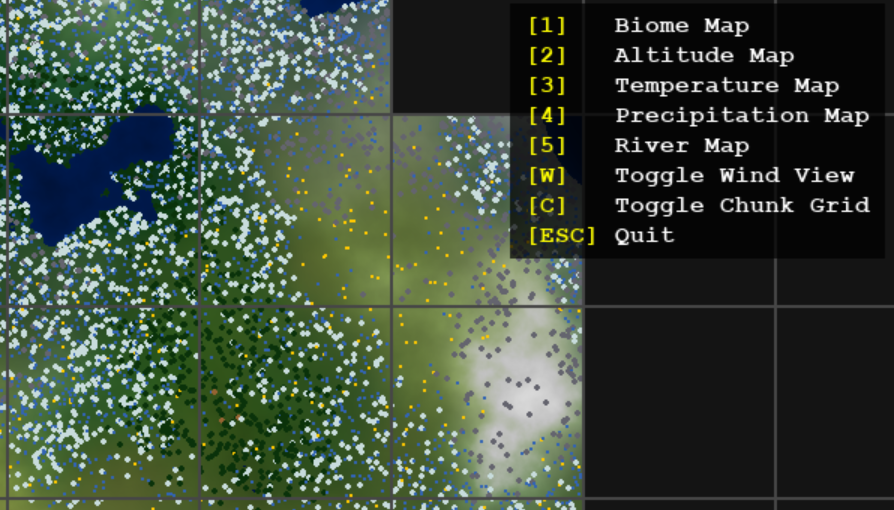}
    \caption{Part of the demo GUI screen showing available visual layers and toggleable options.}
    \label{fig:demo_gui}
\end{figure}

\section{Methodology}

In this section, we go step by step through our pipeline, describing each aspect of the generated world in more detail.

\subsection{Terrain} \label{terrain}

We start by applying a reshaping function to the base terrain represented by \verb|altitude_noise|. Figure \ref{fig:altitude_reshaping} shows the raw noise (a), as opposed to the reshaped noise (b). The reshaping function can be changed to fit any desired terrain shape. For the case of our demonstration, the high altitudes are accentuated to make the mountains more distinct and, in turn, create more plateaus.

\subsection{Temperature} \label{tempandrivers}

The temperature map is determined by a thermodynamic model that considers both base temperature\_noise and the rate at which the air cools with elevation, i.e., the adiabatic lapse rate, which results directly from altitude\_noise. To implement this, the local temperature $T(x,y)$ is defined as a superposition of the noise map and the inverted height map:
\begin{equation}
    T(x,y) = \text{clip}\left( (1 + \lambda) \cdot \mathcal{N}_{\mathit{temp}}(x,y) - \lambda \cdot H(x,y) \right),
\end{equation}
where $\mathcal{N}_{\mathit{temp}}$ represents the base temperature\_noise, $H$ is a smoothed version of altitude\_noise, and $\lambda$ is the cooling coefficient ($0.5$ in our case). This equation ensures that high-altitude terrain remains frozen regardless of the base temperature, enabling the formation of snow-capped peaks in otherwise warm zones.

\subsection{Water Bodies}

A straightforward approach, used in many world-generation implementations, is to generate bodies of water using a global constant threshold (in our case, 0.2) \cite{CivilizationVI}. Any part of the world with an altitude below this threshold would be filled with water.

One issue with this approach is that it allows large bodies of water to form in deserts. The improved solution is to model the water level as an environment map, thereby setting the cutoff value appropriately lower in regions with higher temperatures. With this new temperature-sensitive calculation of the water level, a large region of high temperature can be completely devoid of water sources.

\subsection{Rivers} \label{sec:rivers}

Creating rivers poses the challenge of maintaining continuity. In a chunk-based system based on local calculations, this is solved by introducing a special \texttt{river\_noise} map.

The idea of generating rivers is based on the following property.
As a noise map $\mathcal{N}$ is continuous, for any two points $p_1$ and $p_2$ with noise values $\mathcal{N}(p_1) > 0.5$ and $\mathcal{N}(p_2) < 0.5$, there has to exist a point somewhere between $p_1$ and $p_2$ with a noise value of exactly $0.5$. This divides the plane into regions with noise values $>0.5$ and $< 0.5$, with a fine, continuous dividing line at $0.5$. This is visualized in Figure \ref{fig:river_reshaping}(a). When a river is placed at any coordinate with a noise value close to $0.5$, continuous rivers emerge with no start or end point.
This base river is then extended by applying a reshaping function shown in Figure \ref{fig:river_reshaping}(b). The function maps values near $0.5$ to $0.8$, while other values remain $0$.

Such a modified river map is then subtracted from the terrain map to carve trenches. In regions with low temperatures, these trenches are filled with water due to the water cutoff.

\begin{figure}
    \centering
    \begin{subfigure}[b]{0.48\linewidth}
        \centering
        \includegraphics[width=\linewidth]{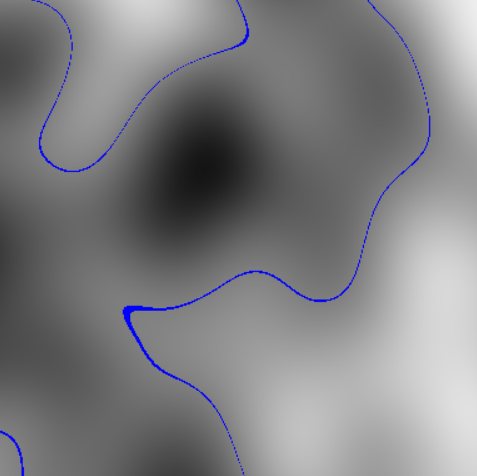}
        \caption{Base rivers}
    \end{subfigure}
    \hfill
    \begin{subfigure}[b]{0.48\linewidth}
        \centering
        \includegraphics[width=\linewidth]{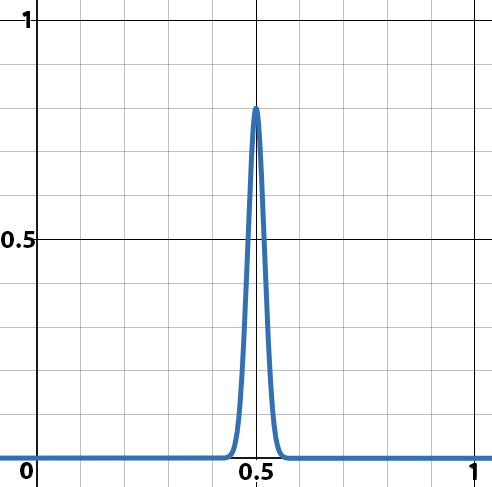}
        \caption{Reshaping function}
    \end{subfigure}

    \caption{Generating rivers. (a) Highlighting noise value 0.5 (in blue), constituting the base of rivers. (b) Reshaping function for creating wider rivers and water bodies.}
    \label{fig:river_reshaping}
\end{figure}

\subsection{Atmospheric and Climate Simulation} \label{climate}

At this stage, we employ three interdependent systems: a thermodynamic model, a wind-field simulation, and a reverse-tracing algorithm. These components operate sequentially to simulate realistic weather patterns within an infinite world.

Unlike scalar fields such as altitude or temperature, the wind is modeled as a continuous vector field $\vec{W}(x,y)$. To generate non-uniform, natural wind currents, two independent layers of noise are utilized, representing the zonal~($u$) and meridional~($v$) components of the wind vector:
\begin{equation}
    \vec{W}(x,y) = \langle \mathcal{N}_{u}(x,y), \mathcal{N}_{v}(x,y) \rangle,
\end{equation}
where $\mathcal{N}$ represents a simplex noise generator with frequency $f \propto 1/\mathrm{scale}$. By combining these components, the system produces a coherent direction and magnitude for every coordinate in the infinite world, preventing a static ``prevailing wind''.

To achieve realistic hydrology, the movement of moisture over time is simulated using our Reverse Characteristic Tracing algorithm.
This is in contrast to, e.g., the AutoBiomes framework \cite{autobiomes}, where forward-propagation is used to simulate moisture by moving air masses forward from a known boundary.

In an infinite procedurally generated world, this is mathematically impossible, as there is no defined ``source'' boundary: the wind originates from an infinitely distant coordinate. To resolve this, the simulation direction can be inverted, implementing a reverse characteristic tracing. Instead of simulating fluid dynamics forward, the moisture in a target pixel is calculated by following a ``virtual air parcel'' backward against the wind vector $\vec{W}$. This guarantees that the simulation is always local and bounded.

The simulation trace follows the path defined iteratively for a finite number of steps. At each step, the air parcel interacts with the terrain and water bodies to update its carried moisture. The update logic consists of three physical interactions (where $H$ is the altitude, $M$ is the current moisture level of the parcel, and various $\delta$ values indicate the amount of moisture that is added or subtracted from $M$ in different environments):

\begin{itemize}

\item \textbf{Moisture Uptake (Evaporation):} If the parcel travels over the ocean ($H < H_{sea}$) or a generated river, it accumulates moisture ($M \leftarrow M + \delta_{pickup}$), where $\delta_{pickup}$ is calculated from surface proximity. This allows large river systems to act as secondary moisture sources for downwind terrain.

\item \textbf{Continental Decay:} As the parcel travels over dry land, it slowly loses moisture ($M \leftarrow M - \delta_{decay}$), simulating the natural dissipation of clouds as they move inland.

\item \textbf{Orographic Rain Shadow:} If the parcel encounters a mountain obstacle ($H > 0.6$), it is forced upward and loses a significant portion of its moisture ($M \leftarrow M - \delta_{mountain} \cdot (H - 0.6)$). This simulates the \textit{Rain Shadow} effect, creating arid deserts on the leeward side of peaks.

\end{itemize}

After the wind simulation, a final pass applies a ``groundwater'' override. If a coordinate is physically close to a riverbed or the coastline, its moisture value is boosted. This ensures that vegetation can thrive along riverbanks (forming riparian zones) even in arid environments with zero atmospheric rainfall (e.g., an oasis or the Nile Delta).

\begin{figure}
    \centering
    \includegraphics[width=0.5\linewidth]{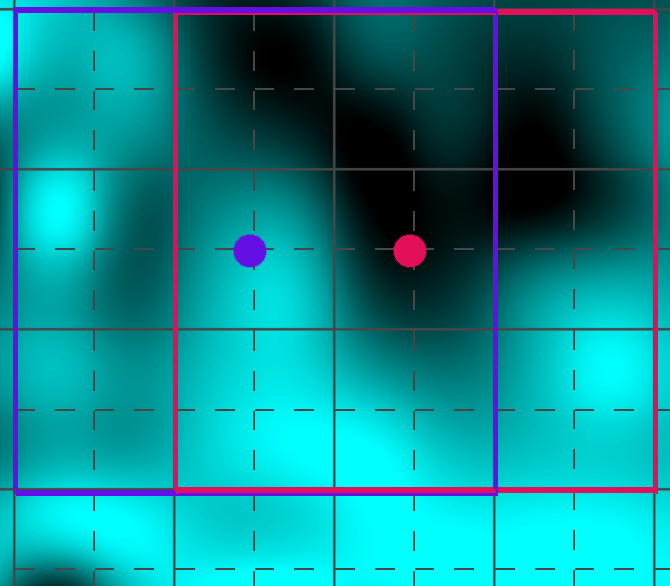}
    \caption{The precipitation maps are rendered with overlap. The gray grid represents the chunks. The blue- and red-marked chunks delineate the areas within the respective rectangles.}
    \label{fig:overlapping_reduced_grid}
\end{figure}

This tracing process, even if accurate, poses a significant performance bottleneck: tracing wind vectors for 80 steps for every single pixel in a $32 \times 32$ chunk requires significant computational power. To address this, we implemented a low-resolution calculation strategy. The moisture values are calculated on a reduced $2 \times 2$ grid, drastically minimizing the simulation count. Afterward, bilinear interpolation is used to upscale these simplified data to the full $32 \times 32$ resolution. The bilinear interpolation sets a pixel by blending together the values of neighboring pixels. Therefore, it introduces sharp visible lines at chunk borders, where neighboring pixels are missing. We overcome this by rendering these neighboring pixels needed for the interpolation explicitly as an ``overhang'', which makes the grid size $6\times 6$. Figure \ref{fig:overlapping_reduced_grid} shows how they overlap.
In theory, for a chunk size of 32 this optimization yields a 28$\times$ performance gain ($32^2/6^2$) and for a chunk size of $128$ a 455$\times$ performance gain ($128^2/6^2$), enabling fluid real-time generation.

According to the generation pipeline, the precipitation map is used in biome generation. The biome generation will introduce blending anyway, so the precipitation map does not need to be computed on a per-pixel basis.

\subsection{Biome Generation} \label{biomes}

Biome generation is performed using a Whittaker diagram, which classifies biomes by temperature and precipitation \cite{whittaker1975communities}. This rule-based approach creates believable results, relying only on local data, and a precalculated, discretized lookup table $\mathrm{Temperature} \times \mathrm{Precipitation}\rightarrow \mathrm{Biome}$ achieves good performance.

We first map the biomes according to the Whittaker diagram, and then blend biomes at the edges (as depicted in Figure~\ref{fig:whittaker_demo}).
Thus, unlike other environment maps, our biome map does not assign a single value to each coordinate, but a vector $[0,1]^N$ of dimension $N$ where $N$ is the number of biomes. This vector represents a probability vector, and all its entries sum up to 1.
This way, every coordinate receives multiple biomes simultaneously. Each biome is assigned a different weight, and the strict, unnatural biome classification is replaced by a smooth transition, allowing us to take advantage of this approach in the next stage.

\begin{figure}
    \centering
    \begin{subfigure}[b]{0.48\linewidth}
        \centering
        \includegraphics[width=\linewidth]{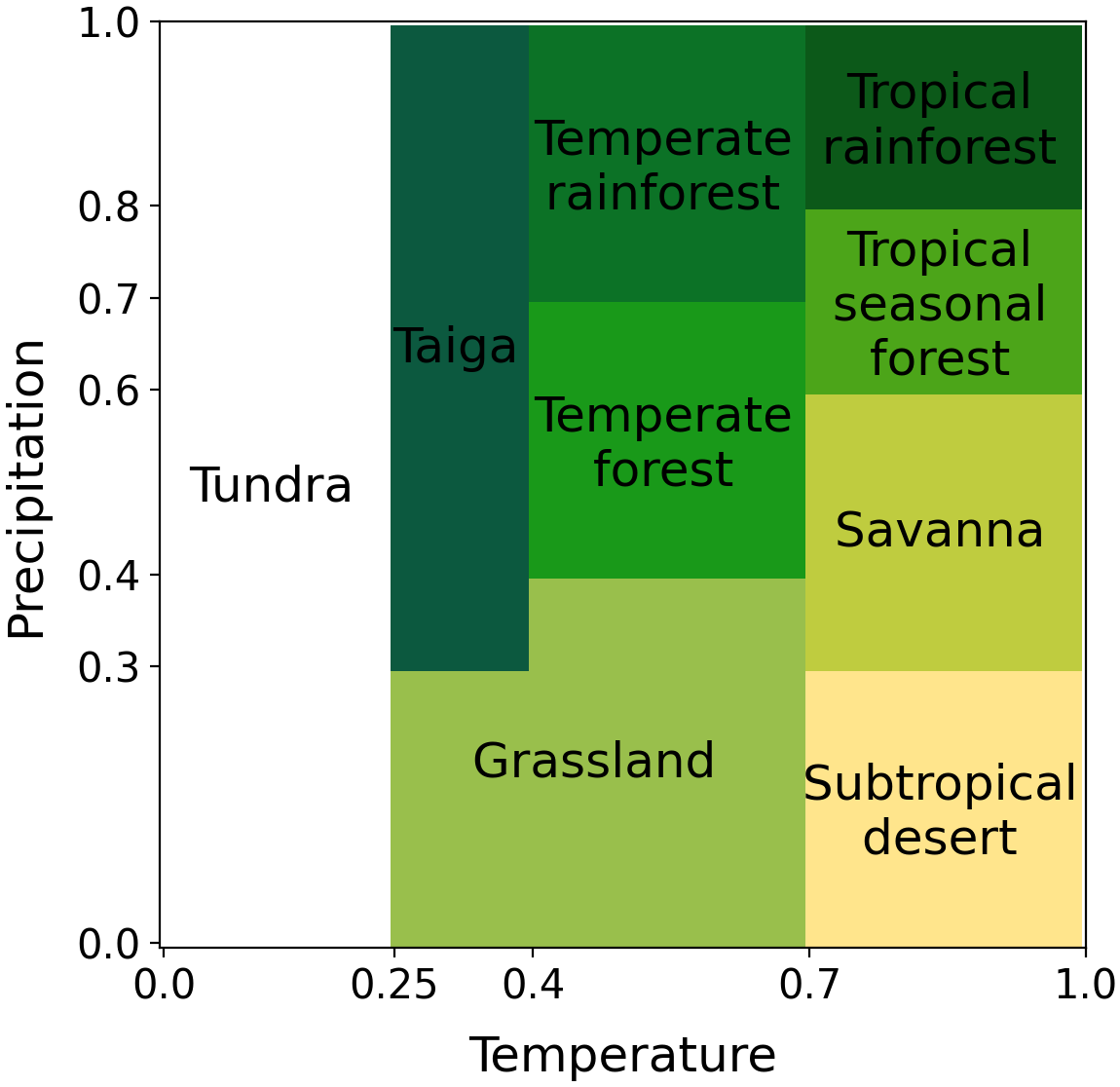}
        \caption{Biomes without blending}
    \end{subfigure}
    \hfill
    \begin{subfigure}[b]{0.48\linewidth}
        \centering
        \includegraphics[width=\linewidth]{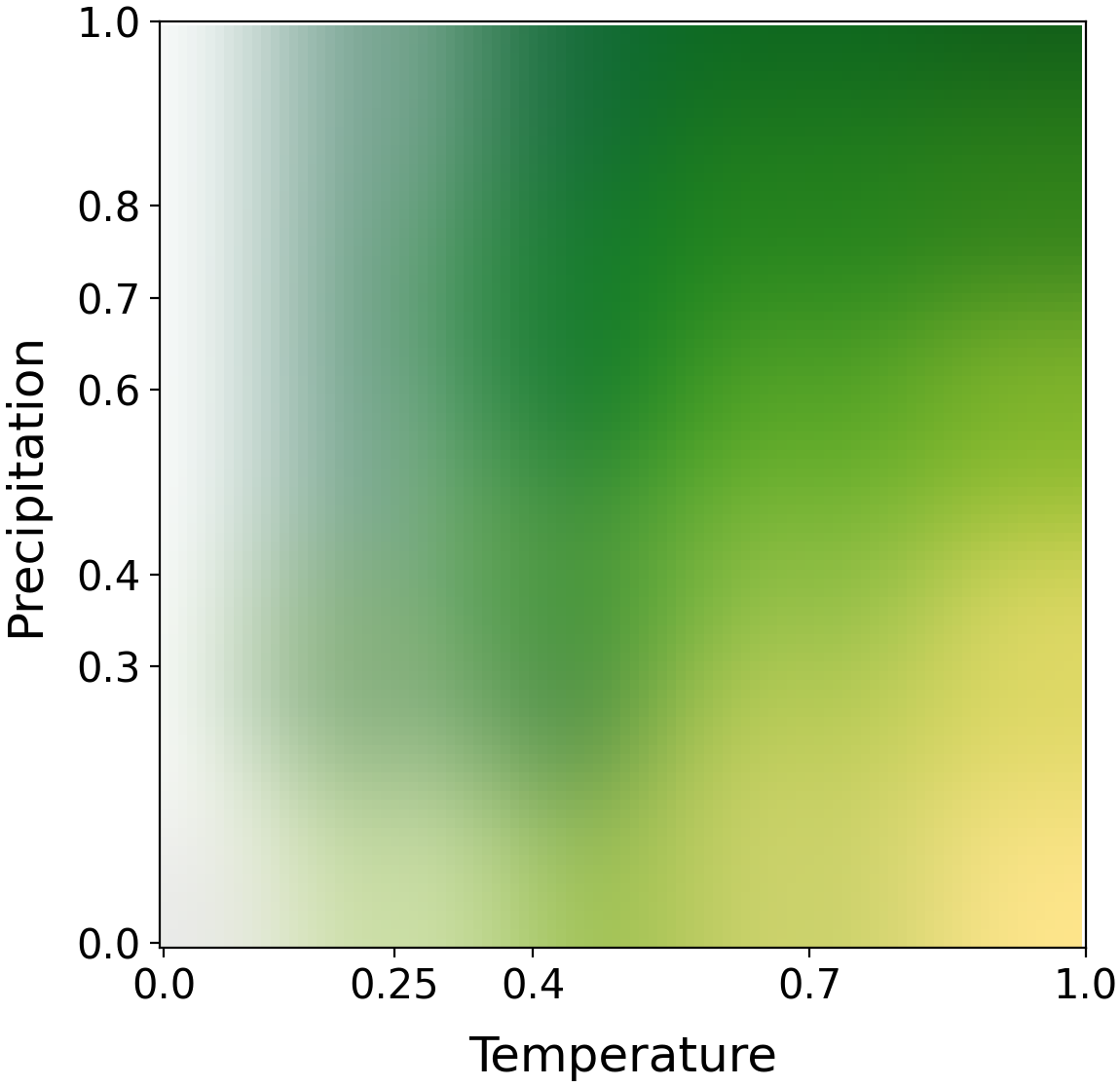}
        \caption{Blended biomes}
    \end{subfigure}

    \caption{A version of the Whittaker diagram used by our system, assigning biomes based on temperature and precipitation. (a) Initial crisp partition. (b) Final Biome Probability Map with smooth transitions.}
    \label{fig:whittaker_demo}
\end{figure}

\subsection{Object Placement} \label{assets}

The final stage of the pipeline transitions from continuous environmental fields (terrain, temperature, moisture) to discrete asset generation. This layer is responsible for populating the world with trees, rocks, and vegetation in a way that respects both the physical biome rules and the requirement for deterministic reproducibility.

A common challenge in infinite-world generation is the problem of order dependence. As the standard pseudo-random number generators rely on a global state, if a player loads chunks in a different order, or reloads a chunk after taking a different path, the generation order influencing the seed might change, causing objects to shift or disappear.

To ensure that a specific tree always appears at the same coordinate regardless of the player's path, our solution discards the global random state in favor of Spatial Hashing.
For every chunk at coordinates $(C_x, C_y)$, a unique and deterministic seed is calculated using bitwise XOR operations:

\begin{equation}
\mathit{Seed}_{\mathit{chunk}} = \mathit{Seed}_{\mathit{global}} \oplus (C_x \times P_1) \oplus (C_y \times P_2),
\end{equation}

\noindent where $P_1$ and $P_2$ are large prime constants. This seed initializes a local random number generator, which produces a $32 \times 32$ \textit{Chance Map} (a grid of white noise values $\in [0,1]$). This mechanism ensures that the initially seeded world remains consistent across multiple generations.

Once the deterministic framework is established, the placement logic is determined by the Biome Probability Map based on the Whittaker diagram. However, rather than iterating over coordinates, a vectorized masking approach is used to generate a \textit{Density Mask} for each asset type.
The system applies specific density rules to the probability vector $\vec{v}$:

\begin{itemize}

\item \textbf{Forests:} These biomes have the highest asset density. They contain oak trees, palms, or snow-covered pines, depending on the specific subtype. Additional ground cover includes mushrooms and berry bushes in wetter variations.

\item \textbf{Deserts:} Arid regions utilize a lower density mask. Cacti, dead bushes, and small rocks are placed.

\item \textbf{Tundra and Alpine:} To simulate harsh and exposed environments, these biomes are free of vegetation. Instead, they feature a high density of geological features (rocks).

\item \textbf{Grasslands:} To differentiate plains from empty terrain, a medium-density mask of wildflowers is applied, creating visual interest.

\end{itemize}

Note that asset placement inherits its continuity from the blended biome map. Thus, for example, a \textit{forest} does not end abruptly. Instead, it fades into neighboring grasslands, and the trees become sparser and sparser as the biome value for \textit{forest} decreases.

\begin{figure}[h!]
    \centering
    \begin{subfigure}[b]{0.48\linewidth}
        \centering
        \includegraphics[width=\linewidth]{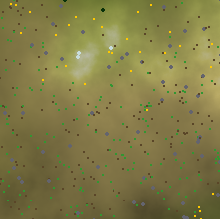}
        \caption{Desert}
    \end{subfigure}
    \hfill
    \begin{subfigure}[b]{0.48\linewidth}
        \centering
        \includegraphics[width=\linewidth]{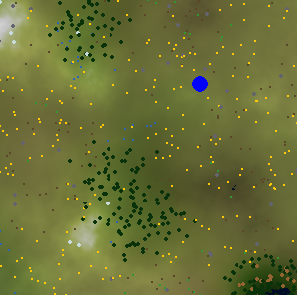}
        \caption{Grassland}
    \end{subfigure}

    \vspace{5mm}

    \begin{subfigure}[b]{0.48\linewidth}
        \centering
        \includegraphics[width=\linewidth]{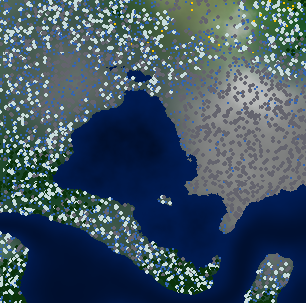}
        \caption{Tundra and Taiga}
    \end{subfigure}
    \hfill
    \begin{subfigure}[b]{0.48\linewidth}
        \centering
        \includegraphics[width=\linewidth]{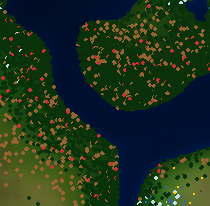}
        \caption{Rain Forest}
    \end{subfigure}

    \caption{Visualizing the object distribution in different biomes.}
    \label{fig:objects}
\end{figure}

\section{Results}

For automatic terrain generation, it is hard either to provide an objective evaluation or to directly compare the results with other scientific works. Therefore, we present and discuss examples of generated content. We also highlight the influence of particular mechanics and discuss their similarities to real-world processes, as was done, e.g., in \cite{autobiomes}. We analyzed the output in the context of ecological coherence, hydrological consistency, and computational performance.

\subsection{Simulation of Orographic Climate}

As illustrated in Figure \ref{fig:orographic_results}, our system successfully reproduces the rain shadow effect, yielding a more realistic moisture distribution than simple noise maps.
The mountain range acts as a moisture barrier, preventing rainfall from reaching the leeward side. This behavior emerges entirely from the interaction between the terrain and wind vector fields, without explicit hard-coding of desert locations.

\begin{figure}
    \centering
    \begin{subfigure}[b]{0.48\linewidth}
        \centering
        \includegraphics[width=\linewidth]{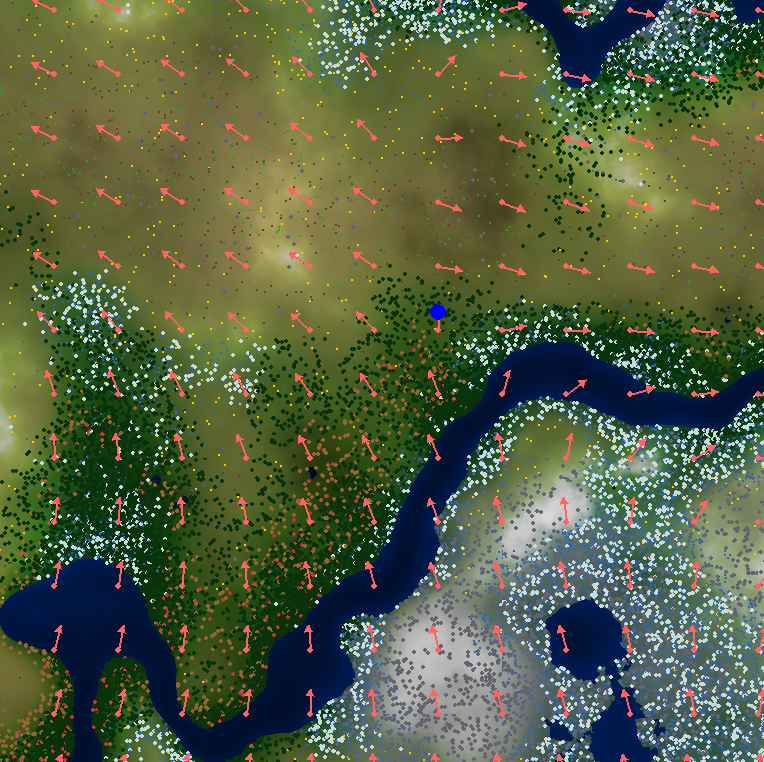}
        \caption{Wind Vectors}
    \end{subfigure}
    \hfill
    \begin{subfigure}[b]{0.48\linewidth}
        \centering
        \includegraphics[width=\linewidth]{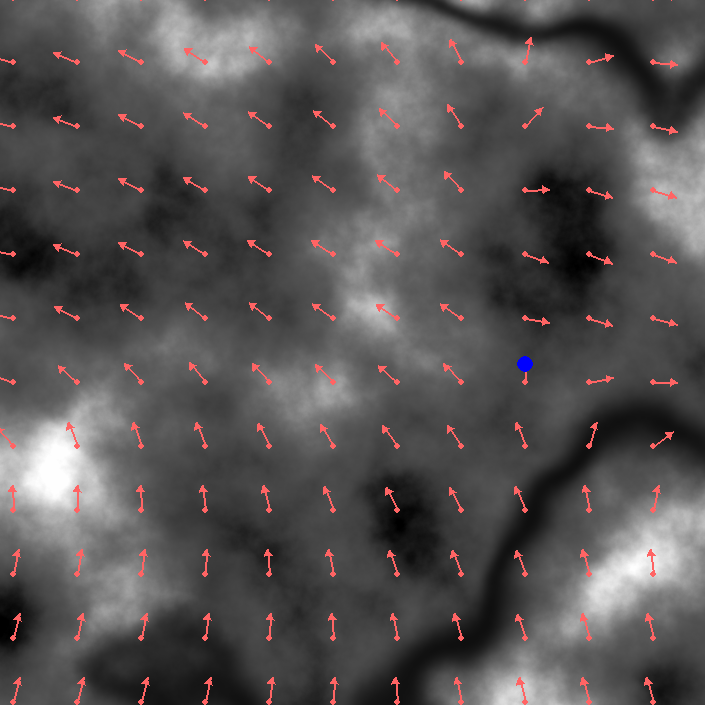}
        \caption{Altitude}
    \end{subfigure}

    \vspace{5mm}

    \begin{subfigure}[b]{0.48\linewidth}
        \centering
        \includegraphics[width=\linewidth]{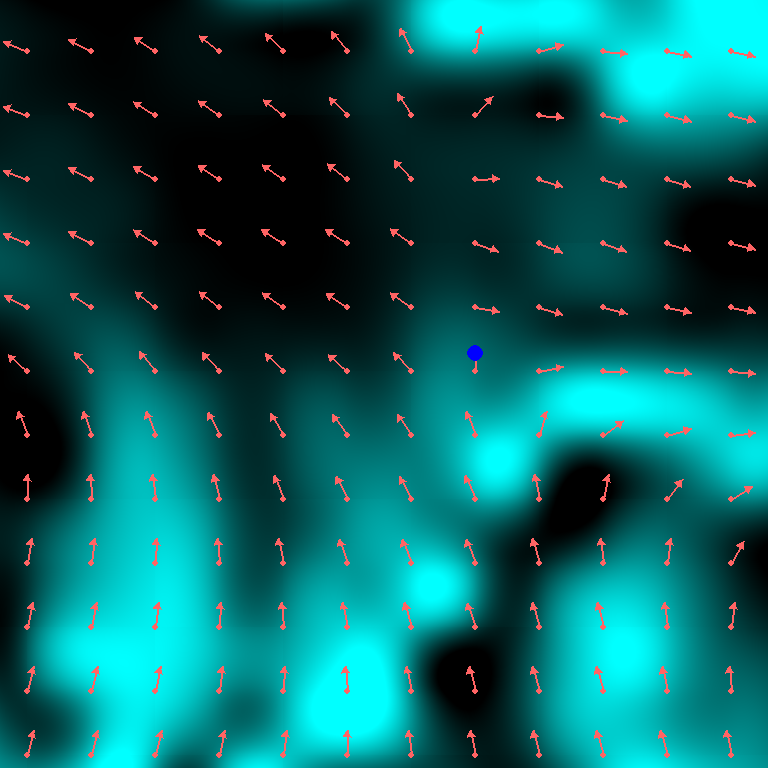}
        \caption{Precipitation}
    \end{subfigure}

    \caption{Visualizing the Orographic Effect. (a): Wind flows West-to-East. (b): The Altitude Map showing the mountain ridge. (c): The resulting Precipitation Map shows the distinct rain shadow.}
    \label{fig:orographic_results}
\end{figure}

\subsection{Ecological Transitions}
The probabilistic Whittaker classification system produces smooth ecotones rather than abrupt biome changes.
As an example, Figure \ref{fig:biomes} demonstrates a transition zone where moisture gradually increases due to the rivers' proximity. The terrain shifts organically from Desert to Grassland, eventually reaching a Tropical Forest.

The continuous blending of textures at the boundaries eliminates the ``patchwork'' artifact common in discrete Voronoi-based biome systems.
Although the actual usage of this feature is very game-dependent, we think the proposed blending idea is a viable alternative that may be suitable for other generators.

\begin{figure}
    \centering
    \includegraphics[width=0.6\linewidth]{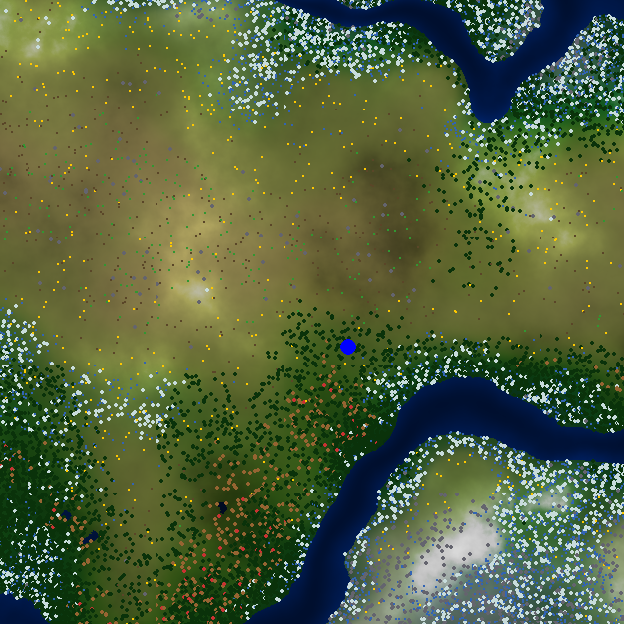}
    \caption{Visualizing the transition between biomes.}
    \label{fig:biomes}
\end{figure}

\subsection{Objects Distribution}

Beyond global biomes, the system successfully generates localized ecological features based on specific rules. Figure \ref{fig:objects} illustrates four examples of distinct biomes: a Desert with sparse cacti, dead bushes, and rocks; a Grassland populated with yellow flowers and scattered trees; a combined Taiga and Tundra, where the Taiga features snow-covered trees and berry bushes, while the Tundra contains only rocks; and finally, a Tropical Rainforest characterized by a dense concentration of trees, including tropical varieties, as well as mushrooms.

The data available for each point in terrain allows for assigning proper vegetation and fauna and flora based on natural habitats, and can be informed by correlations between species' distribution and climate \cite{faunadistributionclimate_2021}.

\begin{figure}[h!]
    \begin{subfigure}[b]{0.48\linewidth}
        \centering
        \includegraphics[width=\linewidth]{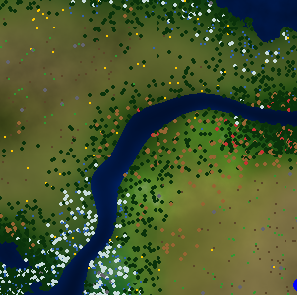}
        \caption{River with assets (dots)}
    \end{subfigure}
    \centering
    \begin{subfigure}[b]{0.48\linewidth}
        \centering
        \includegraphics[width=\linewidth]{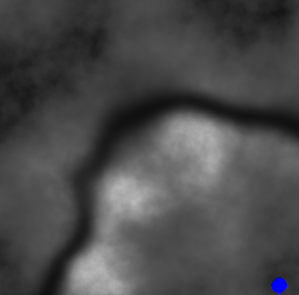}
        \caption{River Altitude}
    \end{subfigure}
    \hfill
    \caption{Visualizing river formation.}
    \label{fig:rivers}
\end{figure}

\subsection{Hydrological Networks}
Unlike standard noise-based generation, which often results in disconnected ``puddles,'' the proposed river engine successfully generates coherent water channels. Figure \ref{fig:rivers} illustrates a river generated within a Subtropical Desert biome.

The visual results demonstrate that the engine accurately identifies river paths and lowers the altitude $H(x,y)$ of the terrain to form realistic trenches, ensuring that the water appears at the correct sea level. Additionally, the simulation shows that rivers can override local biome rules: even when global wind patterns designate a chunk as Desert, the areas surrounding the river are classified as Grassland or Forest, effectively creating an oasis ecosystem.

The downside of our approach is that it does not take into account gravity-based flow of the water, and that generated rivers usually do not have any origin points.
We are aware of these issues, and they are subject to future work.
The current effect is locally believable and allows for infinite chunk-based generation, which was our primary goal.

\subsection{Performance Analysis}
A very useful property for an infinite world generation is real-time performance. We compared the generation time of 20 precipitation maps using the naive pixel-perfect wind trace ($128 \times 128$ resolution) against 100 maps with the multi-resolution optimization ($6 \times 6$ grid with bilinear upscaling). The average runtime of the naive approach amounts to 2546.47 milliseconds. The multi-resolution optimization takes, on average, 17.97 milliseconds, yielding an approximately 140$\times$ speedup in practice.

\section{Conclusions and Future Work}

Our framework generates coherent infinite top-down 2D landscapes by layering deterministic physical simulations over continuous noise fields to ensure local consistency across chunk boundaries. We introduce a Reverse Characteristic Tracing algorithm that reproduces global phenomena like rain shadows in unbounded environments by maintaining strictly local, bounded computations.
The use of noise map properties for river generation enabled coherent river courses across chunk boundaries, and the multi-resolution upscaling showed that these complex climatic interactions are computationally feasible for real-time execution.
Ultimately, the results support that prioritizing local consistency through rule-based systems provides a computationally feasible, scalable, and robust foundation for procedural game environments.

The current implementation sacrifices river believability in favor of unbounded generation. One potential improvement is the introduction of a hydraulic erosion model that would allow rivers to form naturally in valleys, create lakes, and merge into branching systems. Wind patterns could be tied to differences in the temperature map, thus simulating the natural world, enabling the appearance of more complex effects such as seasonal monsoons or local sea breezes. Finally, there is also a practical case for introducing the global world scale, establishing equatorial or polar zones, and forcing modified temperature patterns in the respective regions. This can be done by extending the temperature-noise reshape function to take a position as an additional argument. We plan to address these potential extensions to the system in future work.

\bibliographystyle{IEEEtran}
\bibliography{bibliography}

\end{document}

%% file: img/generation_pipeline.tex
\footnotesize{
\begin{tikzpicture}[
    node distance=0.4 and 0.4,
    every node/.style={
        draw,
        rectangle, rounded corners,
        minimum width=50,
        minimum height=13,
        align=center
    },
    arrow/.style={->, thick},
    noise arrow/.append style={
        gray!90!black,
    },
    noise/.style={
        fill=gray!10!white,
    },
    engine/.style={
        fill=gray!40!white,
    },
    ]
    
    \node[noise] (altitude) {altitude\_noise};
    \node[noise] (temperature_noise) [right=of altitude] {temperature\_noise};
    \node[noise] (river_noise) [right=of temperature_noise] {river\_noise};
    \node[noise] (wind) [right=of river_noise] {wind};
    
    \node[engine] (temperature) [below=of temperature_noise] {temperature};
    \node[engine] (water) [below=of temperature] {water level};
    
    \node[engine] (river) [below=of water] {river};
    
    \node[engine] (terrain) [below=of river] {terrain};
    
    \node[engine] (climate) [below=of terrain] {climate};

    \node[engine] (biomes) [below=of climate] {biomes};
    
    \node[engine] (assets) [below=of biomes] {assets};

    \draw[arrow, noise arrow] (altitude) |- (temperature);
    \draw[arrow, noise arrow] (temperature_noise) -- (temperature);
    
    \draw[arrow] (temperature) -- (water);
    
    \draw[arrow, noise arrow] (altitude) |- (river);
    \draw[arrow] (water) -- (river);
    \draw[arrow, noise arrow] (river_noise) |- (river);
    
    \draw[arrow, noise arrow] (altitude) |- (terrain);
    \draw[arrow] (river.south) -- (terrain.north);
    
    \draw[arrow] (terrain) -- (climate);
    \draw[arrow, noise arrow] (wind) |- (climate);
    \draw[arrow] (water.east) -- +(0.86, 0) |- (climate);
    \draw[arrow] (river.south) -- +(0, -0.15) -- +(1.5, -0.15) |- (climate);

    \draw[arrow] (climate) -- (biomes);
    \draw[arrow] (temperature.east) -- +(1.1, 0) |- (biomes);
    \draw[arrow, noise arrow] (altitude) |- (biomes);

    \draw[arrow] (biomes) -- (assets);
    
\end{tikzpicture}
}

%% file: bibliography.bib
@article{autobiomes,
author = {Fischer, Roland and Dittmann, Philipp and Weller, Ren\'{e} and Zachmann, Gabriel},
title = {AutoBiomes: procedural generation of multi-biome landscapes},
year = {2020},
issue_date = {Oct 2020},
publisher = {Springer-Verlag},
address = {Berlin, Heidelberg},
volume = {36},
number = {10–12},
issn = {0178-2789},
journal = {Vis. Comput.},
month = oct,
pages = {2263–2272},

}

@inproceedings{johnson2010cellular,
  title={Cellular automata for real-time generation of infinite cave levels},
  author={Johnson, Lawrence and Yannakakis, Georgios N and Togelius, Julian},
  booktitle={Workshop on Procedural Content Generation in Games},
  pages={1--4},
  year={2010}
}

@book{whittaker1975communities,
  title={Communities and Ecosystems},
  author={Whittaker, Robert H.},
  year={1975},
  publisher={Macmillan},
  address={New York},
  edition={2nd},
  isbn={9780024273901}
}

@article{archeogamersNMS,
author = {Flick, Catherine and Dennis, L. and Reinhard, Andrew},
year = {2017},
month = {10},
pages = {},
title = {Exploring simulated game worlds},
volume = {1},
journal = {ORBIT Journal},
doi = {10.29297/orbit.v1i2.46}
}

@article{SDTandGames_2024,
author = {Tyack, April and Mekler, Elisa D.},
title = {Self-Determination Theory and HCI Games Research: Unfulfilled Promises and Unquestioned Paradigms},
year = {2024},
issue_date = {June 2024},
publisher = {Association for Computing Machinery},
address = {New York, NY, USA},
volume = {31},
number = {3},
issn = {1073-0516},
journal = {ACM Trans. Comput.-Hum. Interact.},
month = aug,
articleno = {40},
numpages = {74}
}

@misc{CivilizationVI,
  author = {{Firaxis Games}},
  title = {{Sid Meier's Civilization VI}},
  year = {2016},
  publisher = {2K Games},
  howpublished = {Video game},
}

@misc{Factorio,
  author = {{Wube Software}},
  title = {Factorio},
  year = {2020},
  howpublished = {Video game},
  publisher = {Wube Software}
}

@misc{DwarfFortress,
  author = {Adams, Tarn and Adams, Zach},
  title = {{Slaves to Armok: God of Blood Chapter II: Dwarf Fortress}},
  year = {2006},
  howpublished = {Video game},
  publisher = {Bay 12 Games},
}

@article{faunadistributionclimate_2021,
author = {Calatayud, Joaquín and Neuman, Magnus and Rojas, Alexis and Eriksson, Anton and Rosvall, Martin},
year = {2021},
month = {02},
pages = {},
title = {Regularities in species’ niches reveal the world’s climate regions},
volume = {10},
journal = {eLife},
doi = {10.7554/eLife.58397}
}

@article{musgrave1989synthesis,
  title={The synthesis and rendering of eroded fractal terrains},
  author={Musgrave, F Kenton and Kolb, Craig E and Mace, Robert S},
  journal={ACM Siggraph Computer Graphics},
  volume={23},
  number={3},
  pages={41--50},
  year={1989},
  publisher={ACM New York, NY, USA}
}

@article{benevs2002visual,
  title={Visual simulation of hydraulic erosion},
  author={Bene{\v{s}}, Bedrich and Forsbach, Rafael},
  journal={Journal of WSCG},
  volume={10},
  number={1},
  pages={79--86},
  year={2002}
}

@inproceedings{stam2003real,
  title={Real-time fluid dynamics for games},
  author={Stam, Jos},
  booktitle={Proceedings of the game developer conference},
  volume={18},
  number={11},
  year={2003}
}

@article{benevs2006hydraulic,
  title={Hydraulic erosion},
  author={Bene{\v{s}}, Bed{\v{r}}ich and T{\v{e}}{\v{s}}{\'\i}nsk{\`y}, V{\'a}clav and Horny{\v{s}}, Jan and Bhatia, Sanjiv K},
  journal={Computer Animation and Virtual Worlds},
  volume={17},
  number={2},
  pages={99--108},
  year={2006},
  publisher={Wiley Online Library}
}

@article{lim2022visually,
  title={Visually improved erosion algorithm for the procedural generation of tile-based terrain},
  author={Lim, Fong Yuan and Tan, Yu Wei and Bhojan, Anand},
  journal={arXiv preprint arXiv:2210.14496},
  year={2022}
}

@inproceedings{vst2008interactive,
  title={Interactive terrain modeling using hydraulic erosion},
  author={{\v{S}}t'ava, Ond{\v{r}}ej and Bene{\v{s}}, Bed{\v{r}}ich and Brisbin, Matthew and K{\v{r}}iv{\'a}nek, Jaroslav},
  booktitle={ACM siggraph/eurographics symposium on computer animation},
  pages={201--210},
  year={2008}
}

@inproceedings{bezin2010interactive,
  title={Interactive hydraulic erosion using CUDA},
  author={Bezin, Richard and Peyrat, Alexandre and Crespin, Benoit and Terraz, Olivier and Skapin, Xavier and Meseure, Philippe},
  booktitle={International Conference on Computer Vision and Graphics},
  pages={225--232},
  year={2010},
  organization={Springer}
}

@inproceedings{wulff2017deep,
  title={Deep convolutional generative adversarial network for procedural 3d landscape generation based on dem},
  author={Wulff-Jensen, Andreas and Rant, Niclas Nerup and M{\o}ller, Tobias Nordvig and Billeskov, Jonas Aksel},
  booktitle={International Conference on ArtsIT, Interactivity and Game Creation},
  pages={85--94},
  year={2017},
  organization={Springer}
}

@inproceedings{voulgaris2021procedural,
  title={Procedural terrain generation using generative adversarial networks},
  author={Voulgaris, Georgios and Mademlis, Ioannis and Pitas, Ioannis},
  booktitle={European Signal Processing Conference},
  pages={686--690},
  year={2021},
  organization={IEEE}
}

@inproceedings{lochner2023interactive,
  title={Interactive authoring of terrain using diffusion models},
  author={Lochner, Joshua and Gain, James and Perche, Simon and Peytavie, Adrien and Galin, Eric and Gu{\'e}rin, Eric},
  booktitle={Computer Graphics Forum},
  volume={42},
  number={7},
  pages={e14941},
  year={2023},
  organization={Wiley Online Library}
}

@article{goslin2025terrain,
  title={Terrain Diffusion: A Diffusion-Based Successor to Perlin Noise in Infinite, Real-Time Terrain Generation},
  author={Goslin, Alexander},
  journal={arXiv preprint arXiv:2512.08309},
  year={2025}
}

@inproceedings{valencia2019methods,
  title={Methods for procedural terrain generation: A review},
  author={Valencia-Rosado, Luis Oswaldo and Starostenko, Oleg},
  booktitle={Mexican Conference on Pattern Recognition},
  pages={58--67},
  year={2019},
  organization={Springer}
}

@INPROCEEDINGS{9898527,
  author={Zhang, Yuzhong and Zhang, Guixuan and Huang, Xinyuan},
  booktitle={International Conference on Culture-Oriented Science and Technology}, 
  title={{A Survey of Procedural Content Generation for Games}}, 
  year={2022},
  volume={},
  number={},
  pages={186-190},
}

@book{pcgbook,
  author={Shaker, Noor and Togelius, Julian and Nelson, Mark J.},
  title={Procedural Content Generation in Games: A Textbook and an Overview of Current Research},
  publisher={Springer},
  year={2016},
  doi={10.1007/978-3-319-42716-4}
}

@book{yannakakis2025artificial,
    title={{Artificial Intelligence and Games}},
    author={Georgios N. Yannakakis and Julian Togelius},
    publisher={Springer Nature},
    note={\url{https://gameaibook.org}},
    year={2025}
}

@article{Perlin1985,
  author  = {Perlin, Ken},
  title   = {An Image Synthesizer},
  journal = {ACM SIGGRAPH Computer Graphics},
  year    = {1985},
  volume  = {19},
  number  = {3},
  pages   = {287--296},
  doi     = {10.1145/325165.325247}
}

@misc{Ludeon2018RimWorld,
  author       = {{Ludeon Studios}},
  title        = {RimWorld},
  year         = {2018},
  howpublished = {Video Game},
  publisher    = {Ludeon Studios},
}

@misc{Mojang2011Minecraft,
  author       = {{Mojang Studios}},
  title        = {Minecraft},
  year         = {2011},
  howpublished = {Video Game},
  publisher    = {Mojang Studios},
}

@incollection{amato2017procedural,
  title={Procedural content generation in the game industry},
  author={Amato, Alba},
  booktitle={Game Dynamics: Best Practices in Procedural and Dynamic Game Content Generation},
  pages={15--25},
  year={2017},
  publisher={Springer}
}

@mastersthesis{keunen2021infinite,
  title={Infinite spaces: procedural generation of virtual environments with self-overlapping geometry for infinite walking},
  author={Keunen, Hannes},
  year={2021},
  school  ={Maastricht University}
}

@INPROCEEDINGS{9291659,
  author={de Pontes, Rafael Guerra and Gomes, Herman Martins},
  booktitle={Brazilian Symposium on Computer Games and Digital Entertainment}, 
  title={{Evolutionary Procedural Content Generation for an Endless Platform Game}}, 
  year={2020},
  volume={},
  number={},
  pages={80-89},

  }

@mastersthesis{zhou2025procedural,
  title={{Procedural Terrain Generation with Biome Ecosystem and Dynamic Weather}},
  author={Zhou, Yanyan},
  year={2025},
    school  ={Eastern Washington University}
}

@inproceedings{archer2011procedurally,
  title={Procedurally generating terrain},
  author={Archer, Travis},
  booktitle={Annual midwest instruction and computing symposium},
  pages={378--393},
  year={2011}
}

@INPROCEEDINGS{11200410,
  author={Zhang, Shuyue and Xu, Zibo and Liu, Zhenyuan and Liu, Minghe},
  booktitle={ICIVC}, 
  title={Noise Algorithms in Game Terrain Generation}, 
  year={2025},
  volume={},
  number={},
  pages={611-618},
}

@inproceedings{10.1145/311535.311548,
author = {Stam, Jos},
title = {Stable fluids},
year = {1999},
booktitle = {SIGGRAPH},
pages = {121–128},
}
